\documentclass[10pt,twocolumn,letterpaper]{article}
\usepackage[pagenumbers]{cvpr}
\usepackage[T1]{fontenc}
\usepackage{microtype}
\usepackage{colortbl,tabularx}
\usepackage{algpseudocode}
\definecolor{modelred}{RGB}{160,35,35}
\newcommand{\modelname}[1]{\textcolor{modelred}{\textbf{#1}}}
\definecolor{oursblue}{RGB}{226,242,252}
\newcounter{searchalgorithm}

\definecolor{cvprblue}{rgb}{0.21,0.49,0.74}
\usepackage[pagebackref,breaklinks,colorlinks,allcolors=cvprblue]{hyperref}
\hypersetup{pdfauthor={Donghyeon Choi, Hyunmin Cho, Byeonghun Lee, Jee Eun Kim, Kyong Hwan Jin},pdftitle={Constrained Search Spaces for Cost-Efficient Video Understanding Harnesses}}
\title{Constrained Search Spaces for Cost-Efficient Video Understanding Harnesses}
\author{Donghyeon Choi\quad Hyunmin Cho\quad Byeonghun Lee\quad Jee Eun Kim\quad Kyong Hwan Jin$^\dagger$\\
Korea University\\
{\small\ttfamily\{dong\_choi, hyun\_cho, byeonghun\_lee, kimjeeeun98, kyong\_jin\}@korea.ac.kr}}
\newcommand{\durStar}{10.64\,s}
\newcommand{\durPt}{22.41\,s}
\newcommand{\durNext}{48.79\,s}
\newcommand{\durTgif}{3.44\,s}
\newcommand{\durEgo}{180.00\,s}
\newcommand{\durMme}{534.39\,s}

\makeatletter
\patchcmd{\@maketitle}{\vskip .375in}{\vskip 0pt}{}{\PackageError{arxiv-layout}{Top spacing patch failed}{}}
\patchcmd{\@maketitle}{\vskip .5em}{\vskip 0pt}{}{\PackageError{arxiv-layout}{Author spacing patch failed}{}}
\patchcmd{\@maketitle}{\vspace*{12pt}}{\vspace*{0pt}}{}{\PackageError{arxiv-layout}{Teaser spacing patch failed}{}}
\g@addto@macro\@maketitle{\begingroup
\centering
\includegraphics[width=\textwidth,trim=0 7bp 0 9bp,clip]{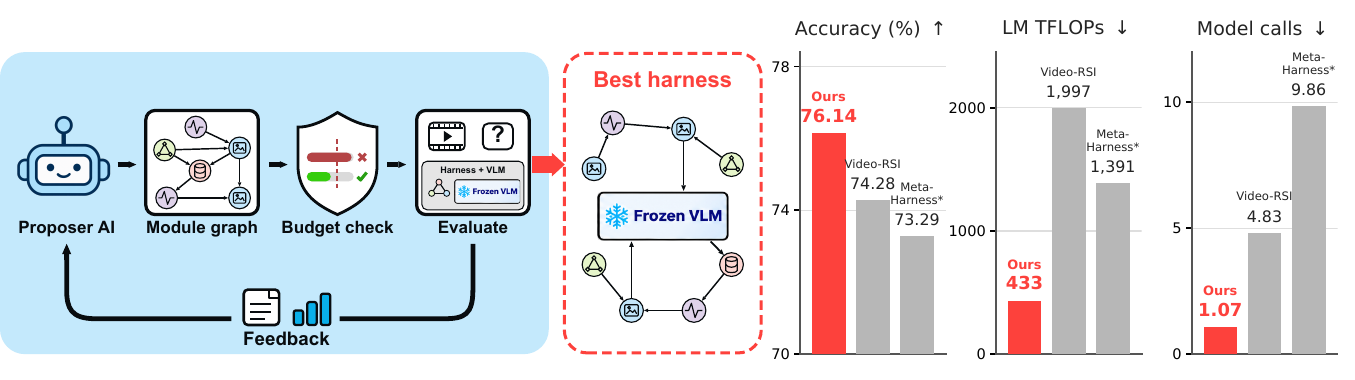}
\captionsetup{type=figure,skip=-7pt}
\caption{\textbf{VideoHarness-SPACE.} \textbf{(Left)} the proposer revises module graph; budget checks precede evaluation with a frozen vision-language base model, and scores and execution records guide further edits. Colors denote skill types in the module graph. The module graph is schematic; we select the harness with the highest accuracy on a separate validation set under fixed visual budgets, keeping the base model frozen. \textbf{(Right)} average accuracy of four-benchmark, estimated base model LM TFLOPs per question, and base model calls per question with Qwen3.6-27B on the same 15,072 questions. *Meta-Harness denotes our historical Meta-Harness-style code-search adaptation~\cite{metaharness}; Video-RSI is adapted to the same base model~\cite{videorsi}. TFLOPs are rounded; the accuracy axis starts at 70\%.}
\label{fig:teaser}
\par\vspace{8pt}\endgroup
}
\makeatother
\begin{document}
\maketitle
\begingroup
\renewcommand{\thefootnote}{\fnsymbol{footnote}}
\footnotetext[2]{Corresponding author.}
\endgroup
\flushbottom
\begin{abstract}
Under a fixed visual budget, video harnesses have to decide what to observe, retain, and revisit. We introduce VideoHarness-SPACE, a search space of executable skill graphs around a frozen vision-language model (VLM). Human-specified skill implementations, input categories, and resource limits define the space; a proposer edits graph connections, activation conditions, and skill parameters. Typed outputs support reuse, while static and runtime checks enforce budgets for every input. With Qwen3.6-27B and a visual budget equivalent to 64 standard-resolution frames, the selected harness achieves 76.14\% on 15,072 questions across four benchmarks, exceeding Uniform-64 by 0.96 points at nearly unchanged estimated base model computation. The same graph improves Qwen3-VL-8B-Instruct over Uniform-64 by 1.52 points without further search. Constrained program search improves video understanding while enforcing fixed visual budgets, without updating model weights.
\end{abstract}

\suppressfloats[t] 
\section{Introduction}
A \emph{harness} specifies the executable workflow through which a model acquires information, invokes tools, and combines intermediate outputs~\cite{metaharness}. Automated agent design uses language-model proposers to generate and revise such programs from evaluation feedback~\cite{adas,metaharness}. Video harness evolution extends this approach to a frozen vision-language model (VLM), which we call the \emph{base model}~\cite{rsi,videorsi,srsi}. Code editing offers broad control over these workflows, but sampled evaluations do not by themselves certify resource bounds for inputs not covered by evaluation. Candidate representation therefore affects efficiency.

Video understanding makes this design consequential. A harness can adjust frame selection and resolution~\cite{aks,qframe}, retrieve relevant events, and retain observations for subsequent reasoning~\cite{videoagent,videotree}. An edit can therefore change both the frames and stored observations available to the base model and the number or size of its calls. Adding observations may recover missing information but also repeat earlier processing; accuracy alone does not separate better allocation from greater consumption. Our goal is to optimize what the model observes, retains, and revisits through harness search while ensuring that every execution path---the sequence of skills activated for an input---respects a fixed visual budget.

Our controlled comparisons highlight why both flexibility and constraints matter. On the harness search set, splitting the same 64-frame allowance across two visual calls improves EgoSchema~\cite{ego} by 4.3 points but lowers Perception Test~\cite{pt} by 5.7 points: a fixed observation schedule does not serve all video questions. Separately, restoring scene retrieval and scene text in an intermediate graph improves six-source accuracy by 0.69 points while preserving frame counts, resolutions, and visual-call counts. These results motivate searching how frame selection, scene retrieval, and memory are combined under a common allowance.

\begingroup
\setlength{\parskip}{0pt}
\vspace{2.2pt}
We introduce \textbf{VideoHarness-SPACE} (\textbf{S}tructured \textbf{P}rogram \textbf{A}ssembly with \textbf{C}onstraint \textbf{E}nforcement), hereafter \textbf{VH-SPACE}, a constrained space of executable skill graphs. Drawing on explicit dependencies in agent graphs~\cite{gptswarm} and resource bounds in program synthesis~\cite{resourcesynthesis}, we make data flow between skills and resource bounds explicit. The proposer jointly revises connections, activation conditions, and the parameters of each skill instance. These include smoothing widths, thresholds, scene-output formats, and event limits. Skill implementations are fixed; the proposer tunes their parameters and connects them. Later skills reuse stored results without rerunning the skill that produced them. Skills retrieve cached object tracks and event records (\emph{scene records}); memory guides which frames to observe next. A validator checks all 12 input-condition combinations (question type, duration, and resolution availability) against limits of 64 standard-frame equivalents and four visual calls. Runtime guards enforce these limits during execution.

\vspace{2.2pt}
Across 30 search rounds, the validator rejects four of 90 proposals before evaluation on the 2,100-question search set, avoiding 8,400 candidate--question evaluations. With Qwen3.6-27B, the graph selected on a separate validation set reaches 76.14\% on 15,072 questions across STAR, MVBench, Video-MME, and MLVU, exceeding Uniform-64 by 0.96 points with only 0.56\% more estimated base model LM computation. It averages 1.07 base model calls per question, compared with 4.83 for the released Video-RSI program and 9.86 for our Meta-Harness-style adaptation. The unchanged graph improves Qwen3-VL-8B-Instruct over Uniform-64 by 1.52 points. Our contributions are:
\begin{itemize}
\item \textbf{A budget-certified program space.} Typed outputs and execution-path checks bound cumulative visual input and visual calls before candidate evaluation.
\item \textbf{Composable frame selection and memory.} Tunable skills and reusable outputs let search connect observation, scene retrieval, and memory under fixed resource contracts.
\item \textbf{Empirical evaluation and analysis.} Accuracy, base model computation, transfer across base models, and controlled allocation experiments characterize the programs found in this space.
\end{itemize}
\par\endgroup

\section{Related Works}
\begin{figure*}[t]
\centering\includegraphics[width=\textwidth]{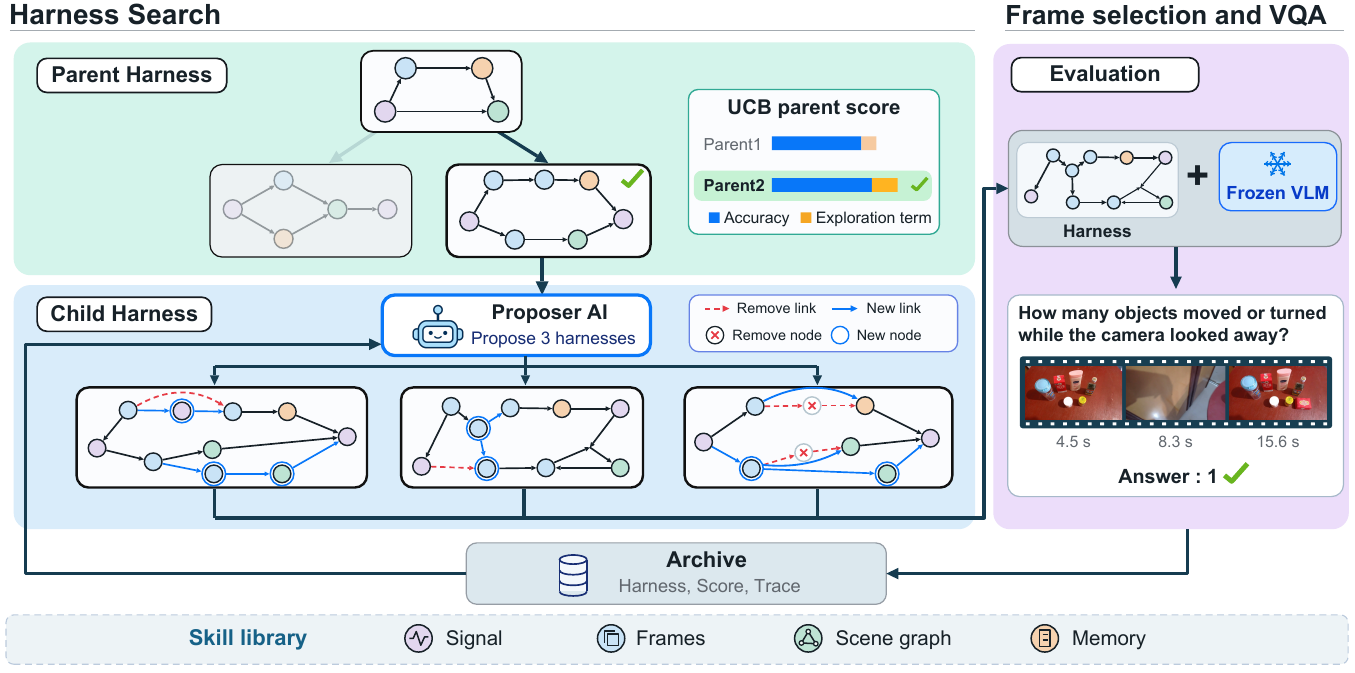}
\caption{\textbf{Overview of VH-SPACE.} An upper confidence bound (UCB, Eq.~\ref{eq:parent}) combines accuracy on the search set with an exploration term to select a parent. The proposer, Claude Opus~5.5, edits its skill graph to produce three candidates. Blue rings and arrows mark new nodes and links; red dashed arrows and crosses mark removed links and nodes. Graphs and UCB bars are schematic. Each candidate is evaluated with the frozen base model. The right panel shows a Perception Test example~\cite{pt}: one object moved or turned while the camera looked away. Only three of the 64 input frames are displayed. Candidate programs, scores, and per-question execution records are saved in the archive to guide the proposer's next revision.}
\label{fig:search}
\end{figure*}

\noindent\textbf{Harness and program optimization.}
DSPy~\cite{dspy} compiles declarative LM modules into optimized pipelines; ADAS~\cite{adas} discovers agents through code. Meta-Harness~\cite{metaharness} revises harnesses using archived programs and execution records, while GEPA~\cite{gepa} evolves prompts with reflective feedback and Pareto selection. We retain feedback-driven revision but expose a graph of parameterized video skills. Connections define data flow between skills, parameters control each operation, and declared frame bounds permit checks before evaluation. This bounds the frames presented to the base model while leaving selection and reuse editable.

\medskip\noindent\textbf{Graph workflows and budgets.}
GPTSwarm~\cite{gptswarm} optimizes agent nodes and edges, and AFlow~\cite{aflow} searches code-represented workflows using Monte Carlo tree search. Harness-G~\cite{harnessg} studies retrieval actions and credit assignment through reinforcement learning. Graph structure alone is therefore not our novelty. Drawing on resource-guided synthesis~\cite{resourcesynthesis}, we attach consumption bounds to typed frame lists and check every permitted execution path. The fixed skills and input categories restrict executable combinations, while numeric parameters remain tunable. Our validation bound (Sec.~\ref{sec:method}) concerns program checking, not total search complexity.

\medskip\noindent\textbf{Video agents and harness evolution.}
VideoAgent~\cite{videoagent} combines memory and tools; VideoTree~\cite{videotree} organizes query-relevant observations hierarchically. VideoHarness-RSI~\cite{rsi} and Video-RSI~\cite{videorsi} evolve programs around frozen base models. VideoHarness-SRSI~\cite{srsi} structures feedback and scheduling, while VidHarness~\cite{vidharness} combines MCTS, multi-fidelity evaluation, and workflow selection for different budgets. These methods already address resource use. Our focus is complementary: an editable program whose connections and skill parameters can change while the visual allowance remains an invariant on every permitted execution path.

\medskip\noindent\textbf{Frame allocation.}
Adaptive Keyframe Sampling~\cite{aks} balances relevance and coverage; BOLT~\cite{bolt} uses query--frame similarity and inverse-transform sampling; Q-Frame~\cite{qframe} adapts selection and resolution. We make these decisions composable with temporal processing and memory: an earlier visual call can change the retrieval query and hence the next call's frames. The contribution is this composition under a shared allowance, rather than a new similarity model or filter.

\medskip\noindent\textbf{Reusable video observations.}
LLoVi~\cite{llovi} aggregates clip descriptions for question answering. Action Genome~\cite{actiongenome}, scene-graph VQA~\cite{vsgqa}, and VideoEvoHarness~\cite{evo} use structured video representations. Our graph controls when cached object tracks and event records reach the base model, with editable retrieval parameters. Record extraction contributes to end-to-end cost. Reusable records also decouple observation from answering: a later skill can consume an earlier result instead of requesting the same visual information again. Search therefore determines both which operations run and how their outputs are reused under the shared visual budget, without updating the base model's weights.

\pagebreak 
\section{Method}
\label{sec:method}
\begin{figure}[t]
\centering\includegraphics[width=\linewidth]{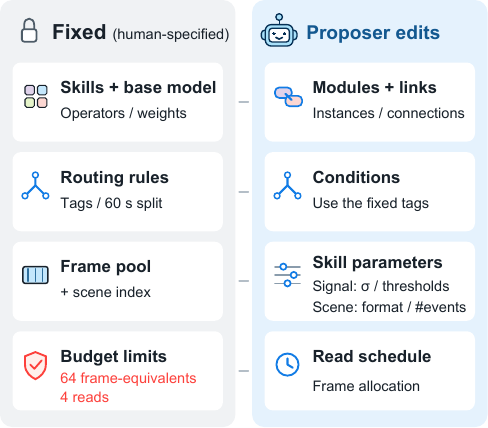}
\caption{\textbf{Fixed(human-specified) and Editable Components.} Search changes the program, not its operators or resource contract.}
\label{fig:space}
\end{figure}

VH-SPACE represents frame selection and observation reuse as executable skill graphs, providing \emph{checkability} of every execution path, \emph{reuse} of typed outputs, and \emph{locality} of edits to downstream consumers. Figures~\ref{fig:search} and~\ref{fig:space} show the search loop and fixed versus editable components.

\subsection{Budget-constrained allocation}
For video $v$ and question $q$, fixed rules assign an \emph{input-condition combination} $\tau(v,q)\in\Pi$ from question mode (find, count, order), duration (below 60 seconds or otherwise), and high-resolution availability. These give $|\Pi|=3\times2\times2=12$ combinations. Each activates a sequence of skills, its \emph{execution path}; combinations may share paths. These rules do not use dataset identity.

A \emph{visual call} is one base model invocation with video frames. Let $\mathcal R_\pi(G)$ contain the active visual calls for combination $\pi$. A call receiving at most $k_r$ frames has weight $w_r=1$ for standard frames and $w_r=4$ for high-resolution frames. For every $\pi\in\Pi$, we require
\begin{equation}
 C_\pi(G)=\sum_{r\in\mathcal R_\pi(G)}w_r k_r\le B,
 \quad |\mathcal R_\pi(G)|\le R,
 \label{eq:budget}
\end{equation}
with $B=64$ and $R=4$. Repeated presentation of a frame is charged again. Sixteen high-resolution frames and 64 standard frames exhaust the same visual allowance. These limits bound visual input and calls, not total tokens, preprocessing time, or end-to-end FLOPs.

\subsection{Typed skill graphs}
A graph is an ordered list of at most 40 nodes. Each node $j$ specifies a skill $o_j$, named inputs $I_j$, parameters $\theta_j$, an activation condition $c_j$, and an output name $u_j$. With a store $Z$ of intermediate outputs, execution is
\begin{equation}
 Z[u_j]\leftarrow o_j\big((Z[i])_{i\in I_j};\theta_j\big)
 \quad\text{if }c_j(\tau)=1.
 \label{eq:execution}
\end{equation}
References point to earlier definitions, making dependencies acyclic. Outputs include time series, frame lists, text, memory, and answers. Skills reuse them by name without rerunning their producers. Conditional nodes may overwrite an output of the same kind; inputs use its latest active value. Reconnecting an input changes its consumer and downstream computations. The resulting dataflow exposes reuse and edit dependencies; it does not automatically remove redundant nodes.

\noindent\textbf{Tunable skill instances.}
The proposer edits both structure and $\theta_j$: Gaussian width $\sigma$, signal thresholds, selection counts, retrieval windows, and scene-output format or event count. Skill implementations, the input categories and 60-second threshold, and the cost weights and limits remain fixed. The proposer creates skill nodes, tunes their parameters, and edits activation conditions under fixed interfaces. Parameters are fixed at deployment; inputs determine the execution path and retrieved frames or records.

\noindent\textbf{Video skills.}
SigLIP~\cite{siglip} scores a precomputed frame pool against the question, options, or missing details from memory. Temporal skills apply Gaussian smoothing~\cite{lindeberg}, locate peaks, partition time, and retrieve nearby windows. Selectors return frame indices, and a capped merge combines candidate lists. A visual note-taking skill stores timestamped observations and missing details; those details can become a new retrieval query before answering. Short-source pools contain up to 128 uniform frames; EgoSchema and Video-MME medium use one frame per second. The allowance covers frames presented to the base model, not the feature pool.

\noindent\textbf{Scene records.}
Scene records contain cached SAM~3 object tracks~\cite{sam} and timestamped events inferred from geometric cues, including relative depth from Depth Anything V2~\cite{depth}. Retrieval can return frames near an event or a short scene description. These estimates can miss objects or confuse proximity with contact. Cached tracks are shared across candidates. Search controls retrieval, event limits, and output format; question-specific memory can redirect retrieval toward missing details.

\subsection{Execution-path budget checks}
Before evaluation, the validator checks operations, arguments, earlier-output references, input categories, and input kinds. It then accounts for visual consumption for all 12 combinations using Eq.~\ref{eq:budget}. This covers execution paths that the finite evaluation set might never activate. Capped selectors and merges return $\mathsf{Frames}_{\le k}$, frame lists with declared cardinality bound $k$. The implementation uses that declared cap conservatively rather than inferring a tight union cardinality. Unbounded frame lists cannot enter a visual call. For alternative inputs, execution uses the first nonempty frame list, so validation takes the maximum of their bounds.

\noindent\textbf{Proposition 1 (conditional budget certification).}
If skill implementations respect their interfaces and declared bounds, every execution of an accepted graph satisfies Eq.~\ref{eq:budget}. \emph{Proof sketch.} Fixed rules assign each input one combination $\pi\in\Pi$. Earlier-output references allow bounds to propagate in execution order, including conditional overwrites and alternative inputs. Each active call receives at most its certified $k_r$ frames; validation checks their weighted sum and count on the corresponding execution path. Runtime guards independently reject calls that exceed the actual cumulative allowance.

Search maximizes accuracy over $\mathcal G_{B,R}$, the graphs satisfying interface, node-limit, and path-budget checks. Discrete skill choices and connections coexist with tunable numeric parameters, so this space need not be finite. The caps $B,R$ stay fixed; no learned cost penalty is used. With bounded-size conditions and skill signatures, checking all combinations takes $O(|\Pi|(|V|+|E|))$ operations. This bounds validation, not video evaluation or the entire search.

\subsection{Feedback-driven search}
We use a search set (SEARCH) to evaluate proposals and guide edits, and a separate validation set (VAL) to select the final harness. For the six search sources $D_s$, we score a candidate by
\begin{equation}
 J(G)=\frac{1}{6}\sum_{s=1}^{6}\frac{1}{|D_s|}
 \sum_{i\in D_s}\mathbf1[\hat y_i(G)=y_i],
 \qquad \max_{G\in\mathcal G_{B,R}}J(G).
 \label{eq:score}
\end{equation}
Every accepted proposal is evaluated on all 2,100 search questions. Following Meta-Harness~\cite{metaharness}, an archive retains the programs, scores, and question-level execution records. The proposer, Claude Opus~5.5 (\texttt{claude-opus-5-5})~\cite{opus}, generates three children, emphasizing selection, scene retrieval, and memory or answer fusion, with cross-category edits permitted. Qwen3.6-27B~\cite{qwen27} serves as the frozen base model. A score digest highlights corrections and regressions; accessible search-set records include predictions, visual-call times, memory, and operation outputs. Feedback guides both rewiring and parameter revisions.

A UCB-inspired rule~\cite{ucb} selects a scored parent $g$:
\begin{equation}
 g_t=\arg\max_{g\in\mathcal A_t}
 \left[J(g)+0.02\sqrt{\frac{\log(C_t+2)}{1+k_t(g)}}\right],
 \label{eq:parent}
\end{equation}
where $k_t(g)$ counts its recorded child proposals and $C_t$ counts all child links, including rejected ones. This standard heuristic ranks archive entries directly, rather than performing UCT traversal or value backup~\cite{uct}; no regret guarantee is claimed.

\begin{figure}[t]
\centering\begin{minipage}{\linewidth}\small
\refstepcounter{searchalgorithm}\label{alg:graph-search}
\hrule\smallskip
\textbf{Algorithm \thesearchalgorithm}\enspace VH-SPACE outer loop over harnesses
\smallskip\hrule
\begin{algorithmic}[1]
\Require Initial programs $\mathcal A_0$; SEARCH $D_s$; VAL $D_v$
\Require Rounds $T$; visual cap $B$; read cap $R$
\Ensure Harness selected by validation accuracy $H^\star$
\State $\mathcal A\gets\Call{Evaluate}{\mathcal A_0,D_s}$; $t\gets1$
\While{$t\le T$ and proposer funds remain}
    \State $g\gets\Call{SelectParent}{\mathcal A}$ \Comment{Eq.~\ref{eq:parent}}
    \State $\mathcal C\gets\Call{Propose}{g,\mathcal A,3}$
    \For{$c\in\mathcal C$}
        \State $c\gets\Call{CheckAndRepair}{c,B,R}$
        \State $\Call{RecordParentLink}{\mathcal A,g,c}$
        \If{$\Call{Valid}{c}$}
            \State $(J_c,L_c)\gets\Call{Evaluate}{c,D_s}$
            \State $\mathcal A\gets\mathcal A\cup\{(c,J_c,L_c)\}$
        \EndIf
    \EndFor
    \State $t\gets t+1$
\EndWhile
\State $\mathcal S\gets\Call{TopTen}{\operatorname{Eligible}(\mathcal A),J}$
\State $H^\star\gets\Call{BestOnVal}{\mathcal S,D_v}$
\State \Return $H^\star$
\end{algorithmic}
\hrule
\end{minipage}
\caption{\textbf{Harness Search Algorithm.} $L_c$ stores question-level records. The validator permits one repair when funds remain; rejected proposals retain parent links but receive no search-set score. Finalist reporting is specified in Sec.~\ref{sec:data}.}
\label{fig:algorithm}
\end{figure}

After 30 rounds, candidates have to remain within one point of the initial relevance policy on each of STAR, NExT-QA, TGIF-QA, and EgoSchema. The ten eligible candidates with the highest search-set accuracy are all evaluated on the 1,300-question validation set. The candidate with the highest validation accuracy is selected as $H^\star$ for final evaluation. Further search and selection details are in the supplement.

\section{Experiments}
We test the need for conditional allocation, final accuracy and base model cost, and transfer without further search. Final comparisons share 15,072 questions.
\subsection{Datasets and evaluation}
\label{sec:data}
\noindent\textbf{Search and validation data.}
The search set contains STAR~\cite{star}, Perception Test~\cite{pt}, NExT-QA~\cite{nextqa}, TGIF-QA~\cite{tgif}, EgoSchema~\cite{ego}, and Video-MME medium~\cite{vmm}. Table~\ref{tab:data} lists question counts and clip durations. Search and validation have disjoint question IDs and video paths; medium videos are split by domain into 200 search and 100 validation videos.
\begin{table}[t]
\centering\small
\caption{\textbf{Search and Validation Data.} SEARCH and VAL denote the search and validation sets; counts are questions. Vertical bars indicate counts shared with NExT-QA. Duration is the mean evaluated clip length in the search set, weighting each question once. STAR uses the annotated clip boundaries.}
\label{tab:data}
\newcommand{\datarepeatbar}[1]{\smash{\rule[\dimexpr-\dp\strutbox+#1\relax]{.4pt}{\dimexpr\ht\strutbox+\dp\strutbox-4pt\relax}}}
\begin{tabular*}{\linewidth}{@{\extracolsep{\fill}}lccr@{}}
\toprule Source & SEARCH & VAL & Mean length\\\midrule
STAR & \datarepeatbar{0pt} & \datarepeatbar{0pt} & \durStar\\
Perception Test & \datarepeatbar{4pt} & \datarepeatbar{4pt} & \durPt\\
NExT-QA & 300 & 200 & \durNext\\
TGIF-QA & \datarepeatbar{0pt} & \datarepeatbar{0pt} & \durTgif\\
EgoSchema & \datarepeatbar{4pt} & \datarepeatbar{4pt} & \durEgo\\
Video-MME medium & 600 & 300 & \durMme\\\midrule
Total & 2,100 & 1,300 & \\\bottomrule
\end{tabular*}
\end{table}

\noindent\textbf{Final evaluation and reporting.}
The final set contains 15,072 questions: STAR validation (7,098), MVBench (4,000)~\cite{mvb}, Video-MME short and long (900 each), and MLVU development (2,174)~\cite{mlvu}. The official MLVU development split is used only for final evaluation, not for candidate selection. Avg. equally weights four benchmarks, pooling Video-MME short and long; all medium questions are excluded. Source-video identifier checks, including parent Charades IDs for MVBench clips, found no final video matching the search or validation set within the available identifiers.

All ten finalists are evaluated on the validation set; its top candidate $H^\star$ achieves 80.28\% validation accuracy and 76.14\% final average accuracy (Algorithm~\ref{alg:graph-search}). Final benchmarks are consulted only after search and selection.

\subsection{Baselines and base model usage}
We compare Uniform-16/32/64, the released WeakFT and CardinalityLedger programs of VideoHarness-RSI~\cite{rsi}, the released Video-RSI program~\cite{videorsi}, and our Meta-Harness-style adaptation~\cite{metaharness} on shared questions and model checkpoints. Released programs retain their original search histories and operating policies. Our Meta-Harness-style code search and graph search use matched search conditions and the same final-candidate selection procedure. WeakFT and CardinalityLedger can construct shared video memory from up to 320 frames, with up to 40 frames per call. Video-RSI allows up to 256 frames across tools. Video-RSI receives no ASR or subtitles.

\begin{table*}[t]
\centering\small
\caption{\textbf{Final Benchmark Results.}
Base model usage averages recorded Qwen calls over 15,072 questions; shared video memory is charged once per clip. Frames count repeated presentations, cropped views, and grid thumbnails; calls include text-only use. TFLOPs estimate base model LM computation (Sec.~\ref{sec:reader-cost}). Avg. equally weights four benchmarks, pooling Video-MME short and long. Bold and underline mark the best and second-best non-uniform methods within each base model (accuracy $\uparrow$; usage $\downarrow$).}
\label{tab:main}
\newcommand{\uniformseparator}{\noalign{\vskip 1.4pt\hbox to \textwidth{\color{black!50}\xleaders\hbox{\rule{2.3pt}{.35pt}\kern1.7pt}\hfill}\vskip 1.4pt}}
\setlength{\tabcolsep}{2pt}
\begin{tabularx}{\textwidth}{@{}l>{\centering\arraybackslash}Xcc*{6}{>{\centering\arraybackslash}X}@{}}\toprule
& \multicolumn{3}{c}{Base model usage (per question)} & \multicolumn{5}{c}{Benchmark accuracy (\%) $\uparrow$} & Overall\\
\cmidrule(lr){2-4}\cmidrule(lr){5-9}\cmidrule(lr){10-10}
& & & & & & \multicolumn{2}{c}{Video-MME} & & \\
\cmidrule(lr){7-8}
Harness & {\footnotesize Frame\,$\downarrow$} & {\footnotesize Model call\,$\downarrow$} & {\footnotesize TFLOPs\,$\downarrow$} & STAR & MVBench & Short & Long & MLVU & Avg.\\\midrule
\multicolumn{10}{l}{\modelname{Qwen3.6-27B}}\\
Uniform-16 & 16.00 & 1.00 & 113.46 & 75.77 & 70.18 & 77.33 & 58.33 & 66.19 & 69.99 \\
Uniform-32 & 31.96 & 1.00 & 221.13 & 77.22 & 71.25 & 81.11 & 62.00 & 71.80 & 72.96 \\
Uniform-64 & 62.92 & 1.00 & 430.98 & 77.43 & 71.18 & 83.33 & 63.67 & 78.61 & 75.18 \\
\uniformseparator
VH-RSI (WeakFT) & 72.42 & 7.93 & 715.30 & 72.10 & 64.95 & 79.22 & 62.67 & 74.93 & 70.73 \\
VH-RSI (CardinalityLedger) & 168.47 & \underline{2.17} & \underline{486.03} & 75.81 & \textbf{71.30} & 82.78 & \underline{65.00} & \textbf{81.55} & \underline{75.64} \\
Video-RSI~\cite{videorsi} & \textbf{41.10} & 4.83 & 1,996.75 & 74.36 & 70.88 & \underline{83.11} & 63.44 & 78.61 & 74.28 \\
Meta-Harness-style~\cite{metaharness} & 207.70 & 9.86 & 1,391.10 & \underline{77.08} & 70.73 & \textbf{83.56} & 64.44 & 71.34 & 73.29 \\
\rowcolor{oursblue}
\textbf{VideoHarness-SPACE} & \underline{58.49} & \textbf{1.07} & \textbf{433.41} & \textbf{77.61} & \underline{71.23} & 82.89 & \textbf{65.78} & \underline{81.37} & \textbf{76.14} \\
\midrule
\multicolumn{10}{l}{\modelname{Qwen3-VL-8B-Instruct}}\\
Uniform-16 & 16.00 & 1.00 & 33.46 & 73.37 & 65.28 & 74.00 & 51.67 & 60.12 & 65.40 \\
Uniform-32 & 31.96 & 1.00 & 65.36 & 74.05 & 65.38 & 76.11 & 54.00 & 67.11 & 67.90 \\
Uniform-64 & 62.92 & 1.00 & 127.54 & 73.78 & 65.33 & 78.00 & 55.67 & 71.94 & 69.47 \\
\uniformseparator
VH-RSI (WeakFT) & 72.43 & 7.94 & 223.90 & 66.54 & 57.25 & 74.11 & 50.00 & 67.43 & 63.32 \\
VH-RSI (CardinalityLedger) & 167.50 & \underline{2.17} & \underline{144.69} & \textbf{74.54} & \textbf{66.50} & \textbf{79.11} & \underline{58.78} & \underline{75.11} & \textbf{71.28} \\
Video-RSI~\cite{videorsi} & \textbf{45.63} & 8.01 & 837.66 & 63.10 & 55.70 & 65.44 & 42.78 & 52.53 & 56.36 \\
Meta-Harness-style~\cite{metaharness} & 159.49 & 7.65 & 315.02 & \underline{73.96} & 65.60 & 76.67 & 54.11 & 66.56 & 67.88 \\
\rowcolor{oursblue}
\textbf{VideoHarness-SPACE} & \underline{58.49} & \textbf{1.07} & \textbf{128.25} & 73.64 & \underline{66.08} & \underline{77.56} & \textbf{59.11} & \textbf{75.90} & \underline{70.99} \\
\bottomrule\end{tabularx}
\par\vspace{2pt}
\begin{minipage}{\textwidth}\raggedright\footnotesize\color{black!65}
\emph{Note.} VH-RSI denotes VideoHarness-RSI~\cite{rsi}. WeakFT and CardinalityLedger are its released harnesses evolved from Uniform-40 and AKS. Meta-Harness-style is our historical code-search adaptation~\cite{metaharness}; the same fixed program is evaluated on both base models. Token counts are aggregated from recorded logical calls, including response-cache hits.
\end{minipage}
\end{table*}

\noindent\textbf{Cumulative base model accounting.}
Frames sum repeated presentations, crops, and grid thumbnails. Shared video-memory construction is charged once per clip and amortized across its questions; text-only calls add calls but no frames. All calls use the table's checkpoint with deterministic decoding. Transfer to Qwen3-VL-8B-Instruct~\cite{qwen8} fixes the graph and its parameters. Preprocessing and extraction of scene records fall outside this accounting.

\begin{figure*}[t]
\centering
\includegraphics[width=\textwidth]{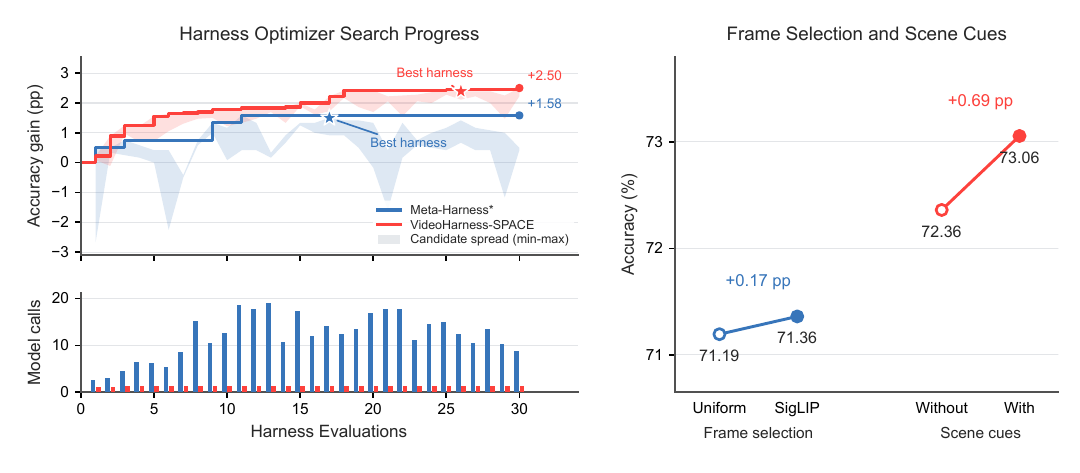}\caption{\textbf{Harness Search Progress.} \textbf{(Left, top)} Best-so-far search-set accuracy gain over each run's best initial seed, in percentage points. Shading shows the range of candidate gains per round; stars mark the selected harnesses at their own gains. The horizontal axis indexes search rounds. \textbf{(Left, bottom)} Base model calls per question, averaged across evaluated candidates in each round. \textbf{(Right)} search-set accuracy with uniform or SigLIP frame selection, and without or with scene cues in an intermediate graph. Gains use unrounded scores. *Meta-Harness denotes our adaptation~\cite{metaharness}.}
\label{fig:search-analysis}
\end{figure*}

\begin{figure}[t]
\centering\includegraphics[width=\linewidth]{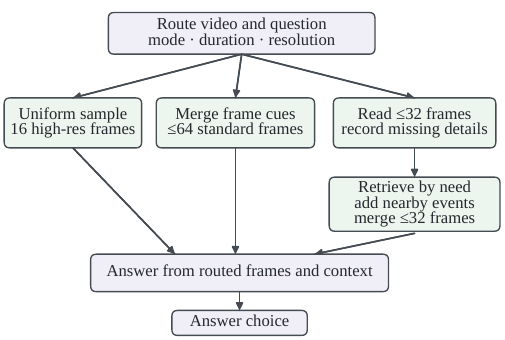}
\caption{\textbf{Reported Skill Graph.} Seven blocks summarize the 40 operations of $H^\star$. Its three observation schedules use 1 visual call with up to 16 high-resolution or 64 standard frames, or 2 visual calls with up to 32 standard frames each. Each has weighted visual cost at most 64.}
\label{fig:selected-graph}
\end{figure}

\begin{figure*}[t]
\centering
\includegraphics[width=\textwidth]{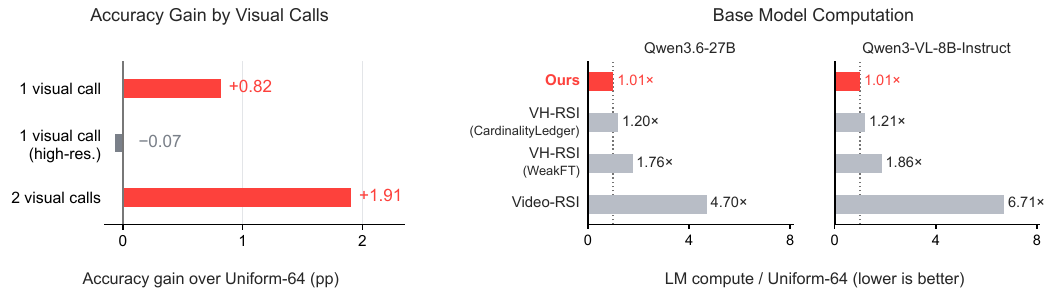}
\caption{\textbf{(Left)} $H^\star$ accuracy gain over Uniform-64 (pp), grouped by observation schedule; high-res.\ denotes high-resolution frames. \textbf{(Right)} Estimated base model LM computation relative to Uniform-64, normalized separately for each base model (lower is better). VH-RSI denotes VideoHarness-RSI~\cite{rsi}.}
\label{fig:execution-analysis}
\end{figure*}

\subsection{Frame allocation and scene records}
\noindent\textbf{Observation schedules need conditional allocation.}
Table~\ref{tab:reading} compares 1 visual call using up to 64 frames with 2 visual calls using up to 32 frames each: memory construction followed by memory-guided frame selection and answering. EgoSchema gains 4.3 points (video-bootstrap 95\% interval, 0.7 to 8.0), while Perception Test loses 5.7 ($-10.8$ to $-0.7$). The intervention changes allocation, retrieval, and memory together. Opposite effects across sources motivate input-dependent observation schedules rather than a universal extra call.
\begin{table}[t]
\centering\small
\caption{\textbf{Visual Calls.} Accuracy (\%) on the 2,100 search-set questions with Qwen3.6-27B. A visual call is one base model invocation with video frames. The 1-call policy uses up to 64 standard frames; the 2-call policy allocates up to 32 per call. The average weights each source equally.}
\label{tab:reading}
\begin{tabular*}{\linewidth}{@{\extracolsep{\fill}}lrrr@{}}
\toprule Source & 1 visual call & 2 visual calls & Change\\\midrule
STAR &\textbf{49.7}&45.3&$-4.3$\\
Perception Test &\textbf{56.0}&50.3&$-5.7$\\
NExT-QA &\textbf{83.0}&82.7&$-0.3$\\
TGIF-QA &\textbf{89.7}&86.3&$-3.3$\\
EgoSchema &75.0&\textbf{79.3}&$+4.3$\\
Video-MME medium &\textbf{74.3}&71.0&$-3.3$\\\midrule
Avg. &\textbf{71.3}&69.2&$-2.1$\\\bottomrule
\end{tabular*}
\end{table}

\noindent\textbf{Scene cues help at matched visual use.}
In an intermediate graph, removing scene retrieval and scene text preserves frame counts, resolutions, and visual-call counts on every search-set question. Restoring both raises six-source accuracy from 72.36 to 73.06\% (Fig.~\ref{fig:search-analysis}), correcting 32 answers and losing 18 for a gain of 0.69 points (paired video-bootstrap interval, 0.03 to 1.36). The two variants average 1.26 visual calls and 52.24 cumulative frames. This supports combining frames and scene records at matched visual use; it does not isolate their contribution to final~$H^\star$.

\subsection{Accuracy under the visual allowance}
With Qwen3.6-27B, VH-SPACE reaches 76.14\% average accuracy, versus 75.18\% for Uniform-64, 74.28\% for Video-RSI, and 73.29\% for Meta-Harness-style. The gain over Uniform-64 is 0.96 points (paired video-bootstrap 95\% interval, 0.32 to 1.56; 2,000 resamples within benchmarks). MLVU gains 2.76 points and Video-MME long gains 2.11, while short Video-MME decreases by 0.44. These intervals compare the selected programs, not variability across searches. The graph uses 58.49 cumulative frames per question versus 62.92 for Uniform-64, supporting conditional redistribution of the visual allowance.

\noindent\textbf{Transfer across base models.}
With Qwen3-VL-8B-Instruct, the unchanged graph reaches 70.99\%, exceeding Uniform-64 (69.47\%) by 1.52 points and Meta-Harness-style (67.88\%) by 3.11 points. CardinalityLedger has the highest average, 71.28\%; the graph's difference is $-0.29$ points (paired interval, $-1.01$ to $+0.41$). The graph leads on Video-MME long and MLVU.

\noindent\textbf{Base model computation.}
\label{sec:reader-cost}
Following Sardana et al.~\cite{sardana}, we estimate LM computation as $2PT/(10^{12}Q)$ TFLOPs per question, where $P$ is nominal LM parameters, $T$ is total input and output tokens across calls, and $Q$ is the question count. Cache hits retain their logged token count. Figure~\ref{fig:execution-analysis} (right) shows VH-SPACE at approximately $1.01\times$ Uniform-64 computation on both base models, accompanying the accuracy gains in Table~\ref{tab:main}. The estimate excludes vision encoding and preprocessing and does not measure latency or throughput.

\section{Analysis}
\subsection{Search and representation}
\noindent\textbf{Certification screens infeasible programs.}
Of 90 proposals, three exceeded the visual allowance and one the node limit. Rejecting them before evaluation avoided 8,400 candidate--question evaluations. Static checks cover input combinations absent from the search set; runtime guards enforce actual use.

\noindent\textbf{Valid edits still require empirical evaluation.}
Of 86 evaluated children, 27 improve on their parent, six tie, and 53 decline. Best eligible search accuracy rises from 71.28 to 73.78\%: a 2.50-point gain, versus 1.58 for Meta-Harness-style from its own best seed (Fig.~\ref{fig:search-analysis}). In the separate restricted-code control using the same skills and guards, graph search reaches 73.78\% versus 63.75\% for code, a 10.03-point advantage. Both use the same validation-based selection procedure.

\noindent\textbf{Harness search cost and model usage.}
Table~\ref{tab:search-cost} shows 47.5\% shorter elapsed search (44.99 versus 23.64 hours), 89.5\% fewer model calls, and 50.8\% lower estimated LM computation per question. Proposer API cost increases by 15.1\% (\$145.43 versus \$167.39). These search-stage measurements are separate from final-benchmark usage and do not measure per-question VQA latency.

\subsection{The reported allocation program}
The 40-operation $H^\star$ maps 12 input-condition combinations to three budget-compliant observation schedules (Fig.~\ref{fig:selected-graph}). Short find questions with high-resolution availability use up to 16 high-resolution frames; other short questions and long find questions with that availability use up to 64 standard frames. Remaining combinations split 32 standard frames for memory and 32 for answering, using missing details to guide scene retrieval.

\noindent\textbf{Gains vary by observation schedule.}
Figure~\ref{fig:execution-analysis} (left) shows gains over Uniform-64 of 1.91 points for 2 standard-resolution visual calls, 0.82 for 1 standard-resolution call, and $-0.07$ for 1 high-resolution call. Memory-guided reobservation has the largest gain, but input conditions define the groups, so this comparison does not isolate the extra call's effect.

\noindent\textbf{Dependencies make edit effects inspectable.}
An initial scene edit changes predictions only for the 309 search questions using its lookup; the other 1,791 are unchanged. A post-selection comparison of the final edit (shot-based missing-detail selection versus one winner per time bin) yields 23 corrections and 24 losses ($-0.01$ macro points).

\begin{table}[t]
\centering\small
\caption{\textbf{Harness Search Cost and Model Usage.} API cost and elapsed time cover search; model usage is per question. Lower is better.}
\label{tab:search-cost}
\setlength{\tabcolsep}{3pt}
\begin{tabular*}{\columnwidth}{@{\extracolsep{\fill}}lcc@{}}
\toprule
Metric & \shortstack{Meta-Harness-\\style~\cite{metaharness}} & VH-SPACE \\
\midrule
Proposer API cost (USD) & \textbf{145.43} & 167.39 \\
Search time (h) & 44.99 & \textbf{23.64} \\
Model calls / question & 12.147 & \textbf{1.275} \\
LM TFLOPs / question & 800.84 & \textbf{394.13} \\
\bottomrule
\end{tabular*}
\end{table}

\section{Limitations}
Matched comparisons evaluate the complete graph-based system; separate ablations are needed to attribute gains to structure, output reuse, or parameter tuning. The effect of UCB parent selection has not been separately ablated. The fixed skill library and input categories constrain expressivity. Scene-cue ablations use an intermediate graph; component-wise interventions on final $H^\star$ would clarify each skill's contribution and interactions. Estimated LM computation excludes vision encoding and extraction of scene records; end-to-end measurements are needed to establish latency gains.

\section{Conclusion}
VH-SPACE makes frame selection and observation reuse searchable while certifying a fixed visual allowance on every execution path. A proposer composes and tunes skills to share observations, retrieve scene records, and guide reobservation. Controlled allocation studies motivate this design; the selected program improves both base models over Uniform-64 at nearly unchanged estimated LM computation. Search uses fewer model calls and less time than Meta-Harness-style, at higher proposer API cost.

\clearpage
{\small\bibliographystyle{ieeenat_fullname}\bibliography{reference_capital}}
\end{document}